\documentclass[conference,letterpaper]{IEEEtran}
\IEEEoverridecommandlockouts
\usepackage{amsmath,amssymb}
\usepackage{graphicx}
\usepackage{xcolor}
\usepackage{cite}
\usepackage{xurl}
\usepackage{array,multirow,pifont}
\usepackage{microtype}
\usepackage{stfloats}
\usepackage{float}
\usepackage[hidelinks,pdfpagelabels=false]{hyperref}
\newcommand{\yes}{\ding{51}}
\newcommand{\no}{\(\times\)}
\begin{document}

\AddToHookNext{shipout/foreground}{%
  \put(0,-36){\makebox[\paperwidth][c]{%
    \fontsize{9}{11}\selectfont\normalfont\color[gray]{0.50}%
    This paper has been accepted for publication in the \textbf{IEEE International Conference on Automation Science and Engineering}%
    \ (\href{https://doi.org/10.1109/CASE58245.2025.11163811}{\textcolor{blue}{CASE}}), 2025.}}%
  \put(49,-734){\parbox[t]{514pt}{\fontsize{7}{8.2}\selectfont\normalfont
    Published version: \href{https://doi.org/10.1109/CASE58245.2025.11163811}{doi:10.1109/CASE58245.2025.11163811}.\par
    \textcopyright\ 2025 IEEE. Personal use of this material is permitted. Permission from IEEE must be obtained for all other uses, in any current or future media, including reprinting/republishing this material for advertising or promotional purposes, creating new collective works, for resale or redistribution to servers or lists, or reuse of any copyrighted component of this work in other works.}}%
}
\title{\LARGE Image Robotic Auto-photographing System for Remote Visual Train Bogie Inspection: A Multi-Environment Gaze-Speed and 3D Clustering Approach}
\author{Nobuaki Aoki and Ryo Sakai\thanks{*This work was not supported by any organization.}\thanks{N. Aoki and R. Sakai are with the Hitachi Central Research Laboratory, Tokyo, Japan (phone: +81 70-7101-4127; e-mail: \{nobuaki.aoki.qn, ryo.sakai.cx\}@hitachi.com).}}
\maketitle

\begin{abstract}
We propose a multi-environment motion-teaching approach for a robotic auto-photographing system designed to replicate an inspector's viewpoint during remote visual inspection of train bogies. The system utilizes a head-mounted device (HMD) to record the inspector's gaze points and head pose, and then determine the robot's camera pose based on them. Previous works extracted camera poses based on dense clusters of gaze points recorded by the HMD, assuming that the inspector's gaze points are concentrated. However, this approach fails to capture large components, where the gaze naturally moves along the surface. Additionally, these methods require the environments for HMD data collection and robot operation to be identical, limiting inspections in locations inaccessible to human inspectors. To address these limitations, we propose a method that leverages gaze speed information in addition to a 3D clustering method to identify both small and large components. The method also adjusts camera poses, enabling the robot to capture images in diverse environments. Experiments conducted in a mock-up environment replicating a real train bogie for HMD data collection, as well as simulations using robot and operational environment models, confirm that the proposed method allows the robot to successfully capture images of all the small and large components, even in environments different from the one where the HMD data was collected.
\end{abstract}

\section{Introduction}

Visual inspection in train bogie maintenance is crucial for ensuring operational safety \cite{ref01,ref02}. Naturally, as the number of trains increases, so do the time requirements and workload. Despite significant resources devoted to inspections, human errors can lead to severe accidents \cite{ref03}. Therefore, automating visual inspections can save time and labor, while also reducing errors by enabling inspectors to concentrate on critical tasks.

\begin{figure}[!t]
\centering
\includegraphics[width=\linewidth]{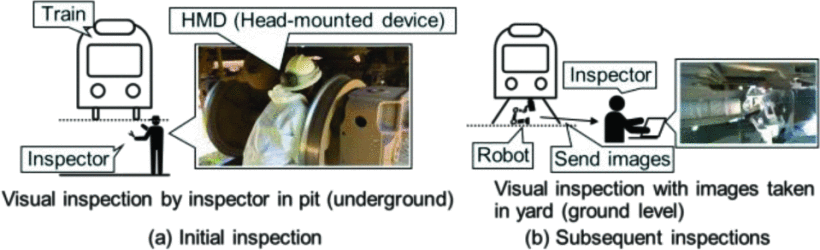}
\caption{Visual inspection of train bogies. (a) Initial in-person inspection by an inspector in a pit. The inspector moves along the train and inspects target components of the bogies, with a head-mounted device (HMD) to record inspection data (e.g., 3D gaze points and camera poses). (b) During subsequent inspections, a robot captures the inspection images in a yard for remote inspection.}
\label{fig:1}
\end{figure}

To reduce the time and labor required for visual inspections, several robotic systems equipped with cameras have been developed for remotely inspecting train bogies, minimizing the need for inspectors to visit the train bogie in person \cite{ref04,ref05,ref06,ref07}. Developing such robotic systems requires optimizing the robot's camera pose based on the work records of inspectors. In medical and social robotics, head-mounted devices (HMDs) have been utilized to record the user's head poses, which are then used to position the robot's camera. This method enables image capture from the user's perspective without requiring specialized robotic skills \cite{ref08,ref09}. Similarly, in train bogie inspections, recording an inspector's head movements via an HMD enables robots to reproduce the inspector's viewpoint when capturing images (Fig.~\ref{fig:1}).

When setting a robot's camera pose using an HMD \cite{ref08,ref09}, the system captures images in every recorded pose, which could generate an excessive number of images for periodic inspections. To reduce the human inspector's stress and workload, it is crucial to eliminate irrelevant images. Previous studies have leveraged eye movements recorded by HMDs to detect gaze, identify user intent, and filter task-relevant data \cite{ref10,ref11}. Applying this approach to visual inspection robots would enable camera poses to be selected based on an inspector's gaze data, ensuring that only meaningful inspection points are captured.

In our previous work, we developed a method to extract inspection-relevant camera poses from HMD-captured gaze data and implemented it in a robotic system that captured images based on those poses \cite{ref12}. To identify key inspection points, we assumed that relevant gaze points would be densely clustered around small inspection targets. We applied 3D clustering techniques to extract these points and determine representative camera poses for the robot.

However, this approach had two major limitations. First, it assumed that inspectors' gaze remained static and concentrated on small components, making it unsuitable for larger inspection targets, such as axles, where gaze naturally moves along the surface. Second, it required the environments used to collect HMD data and the operational environments to be identical. In real-world train bogie inspections by robots, conditions vary between two locations: pits and yards.

A pit is an underground workspace that allows inspectors to have direct access to the underside of a train bogie from below. By contrast, a yard is an open area where inspections must be carried out from ground level, making it difficult (or sometimes impossible) for human inspectors to closely examine the underside. While robots can also be deployed in yards, their camera poses must be adjusted to compensate for the lack of an underground workspace. Since HMD data can only be collected in a pit, methods relying on such data may not generalize well to inspections conducted in yards, thereby limiting their practical applicability.

To address these limitations, we developed a method that extracts inspection-relevant camera poses from HMD-captured gaze data by incorporating both 3D gaze points and gaze speed. Unlike previous approaches that rely solely on clustered gaze points, our method enables the identification of both small and large inspection targets. Additionally, we introduce a camera pose adjustment algorithm, allowing the robot to adapt its camera poses when operating in different environments. This enables inspections to be performed in locations where human inspectors cannot directly access, such as a yard, without requiring additional HMD data collection in that environment.

We experimentally validated our approach by demonstrating its ability to extract inspection-relevant gaze clusters from HMD-captured data for both small and large components recorded in a pit-based mock-up environment, generating robot-camera poses for capturing inspection images. In simulation experiments, the robot successfully captured images of all 23 inspection points in a yard-based inspection environment, and inspectors confirmed the usability of the images for remote inspections.

To summarize, the main contributions of this work are:

\begin{itemize}
\item Proposing a gaze-based camera pose extraction method for both small and large components, which considers both fixations (when the gaze is relatively still) and scanning (when the gaze is in motion).
\item Designing a camera pose adjustment mechanism, which enables a robot to adjust its camera poses when performing inspections in different environments (e.g., transitioning from a pit to a yard) without requiring additional HMD data collection in the new environment.
\item Validating our approach by (1) evaluating the accuracy of extracting inspection-relevant components from gaze data recorded in a pit-based mock-up environment, and (2) assessing the adaptability of extracted camera poses in a simulated yard environment.
\end{itemize}

The remainder of this work is organized as follows. A brief overview of the current developments in robotic inspection system is given in Section II. Section III and IV present the problem definition and proposed method. Experimental setting is described in Section V and its results are reported in Section VI. Section VII summarizes our conclusions.

\section{Related Works}

Various systems aiming to save labor and time required for periodic visual inspection of train bogies have been proposed. These systems can be broadly classified into two categories: systems that acquire images of bogies from either outside the bogies \cite{ref01,ref02,ref03} or inside the bogies. The ``inside-bogie'' robotic systems consist of a camera mounted on a mobile base to capture images of the bogie \cite{ref04}. Some of these robotic systems use a pan-tilt mechanism to change the pose of the camera, and other systems use a robot manipulator (incorporating a camera attached to its end) mounted on a mobile base \cite{ref05,ref06}. Other inside-bogie systems have a thin body with a manipulator storage mechanism for imaging train bogies not only in an inspection area (with an underground space allowing access from underneath the train bogie) but also on normal rails \cite{ref07,ref08}.

To capture inspection-ready images for an inspector, determining the robot's camera pose is crucial. One user-friendly method enables non-experts to set the robot's camera pose through task demonstration, which generates control values for robot operation \cite{ref13}. Using an HMD facilitates robot teaching and enhances operator convenience \cite{ref08,ref09}. For example, it has been applied in telemedicine to define a robot's camera pose \cite{ref08}. Unlike traditional approaches using a keyboard and mouse to operate a camera, this approach enables the rapid teaching of camera pose. As an accessible means for inspectors to determine a robot's camera poses, an HMD is utilized in this work. Use of an HMD to determine robot-camera poses for capturing periodic inspection points on train bogies is demonstrated.

To capture the camera poses for conventional inspection points, the HMD gathers first-person data (i.e., 3D gaze points and camera poses) aligned with the inspector's gaze. However, the methods proposed in \cite{ref08,ref09} use every recorded pose of the HMD to capture images by the robot and collect many irrelevant images. Eliminating these irrelevant images reduces the human inspector's stress and workload.

Prior studies indicate that gaze points are utilized to select task-relevant data from HMD-collected data \cite{ref10,ref11,ref14,ref15}. Gaze-point methods are either 2D \cite{ref14,ref15} or 3D \cite{ref10,ref11} approaches. Although 2D gaze-point-estimation methods are compatible with HMDs limited to camera images and eye movements, they are less accurate when dealing with multiple, visually dense targets \cite{ref16}, specifically for inspections of train bogies, where multiple inspection components may be clustered together.

Many works assume that a human's eyes are fixed in one place to carefully review something \cite{ref17,ref18,ref19}. However, there are some target components for inspection that involve eye movement during the train inspection procedure, for example, axles. Furthermore, few studies have investigated the transition between the environment in which the robot learned to conduct inspections and capture images, and the environment in which it operates.

Our proposed method utilizes 3D gaze points and their speeds to extract camera poses for dynamic and static inspection components in 3D space. Furthermore, it transforms camera poses to successfully capture images even in varying environments.

\section{Problem Definition}

This work aims to capture images for periodic inspection of targeted components of train bogies. The proposed method extracts robot-camera poses for inspection from 3D gaze points and gaze speed recorded by an HMD.

In real-world scenarios, inspections take place in both pits and yards, which have distinct constraints. A pit is an underground workspace where inspectors can directly access the underside of a train bogie, making it suitable for collecting HMD data. However, due to the limited number of pits and their restricted space, the number of vehicles that can be inspected simultaneously is constrained. Meanwhile, a yard is an open space, which does not have such constraints as pits but requires inspections to be conducted from ground level, in the vicinity of obstacles such as railway sleepers, making it impossible for human inspectors to closely examine the underside of a train bogie.

\begin{figure}[!t]
\centering
\includegraphics[width=\linewidth]{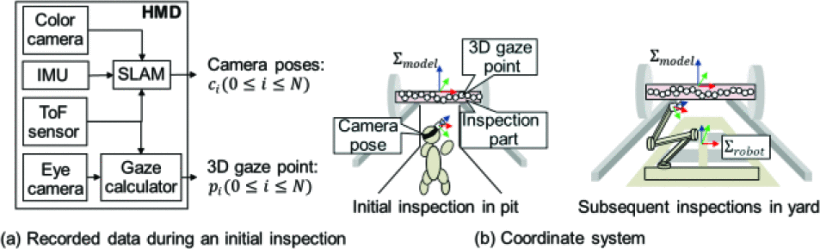}
\caption{Data recorded by HMD. (a) Initial inspection: the HMD outputs 3D gaze points and camera poses. It also records 2D gaze points, point clouds, and color images for visualization only. The 3D gaze points and camera poses are taken as the input data for the proposed method. (b) Coordinate system $\boldsymbol{\Sigma}_{\mathrm{model}}$ and $\boldsymbol{\Sigma}_{\mathrm{robot}}$ used in this study.}
\label{fig:2}
\end{figure}

\begin{figure}[!t]
\centering
\includegraphics[width=\linewidth]{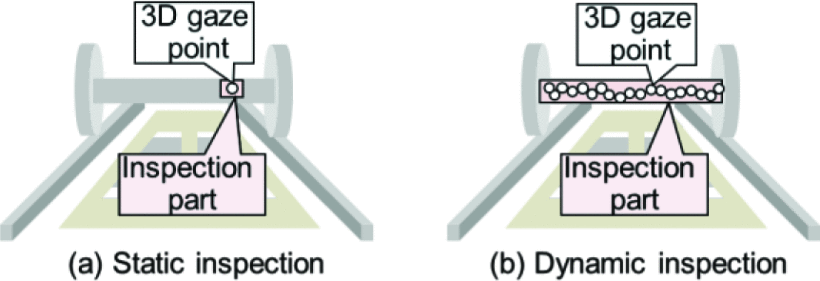}
\caption{Definition of dynamic inspection and static inspections.}
\label{fig:3}
\end{figure}

In this work, we assume that an inspector wears the HMD to collect inspection data (e.g., gaze points and camera poses) in a pit initially, as shown in Fig.~\ref{fig:1}(a). In subsequent inspections (Fig.~\ref{fig:1}(b)), the inspector remotely reviews images captured by a robot in the yard. Since camera poses recorded in a pit may not be directly applicable in a yard, the system must adapt them accordingly.

As shown in Fig.~\ref{fig:2}(a), the robot-camera pose for capturing images is determined from the HMD-recorded gaze points and camera poses. The HMD records camera poses $c_i(0\leq i\leq N)$ and 3D gaze points $p_i=(X_i,Y_i,Z_i)$, $(0\leq i\leq N)$, where $N$ is the number of recorded camera poses. $X_i$, $Y_i$ and $Z_i$ are the x, y and z coordinates of 3D coordinate system, respectively. For visualization of visual information, point cloud $PC_i(0\leq i\leq N)$, 2D gaze point $G_i=(x_i,y_i)$, $(0\leq i\leq N)$, and color image $I_i(0\leq i\leq N)$ are also recorded. $x_i$ and $y_i$ are the x and y coordinates of image coordinate system, respectively.

Camera pose $c_i$ is a four rows $\times$ four columns homogeneous transformation matrix, expressed as $c_i=\left(\begin{smallmatrix}\mathbf{R}&\mathbf{t}\\\mathbf{0}&1\end{smallmatrix}\right)$, where $\mathbf{R}$ is a three rows $\times$ three columns rotation matrix, and $\mathbf{t}$ is a three rows $\times$ one column vector that indicates translational movement in space. It is obtained by SLAM (simultaneous localization and mapping) using the point cloud from the ToF (time of flight) sensor, the color image obtained from the color camera mounted in the HMD, and the angle and acceleration obtained from the IMU (inertial measurement unit) also mounted in the HMD.

3D gaze point $p_i$ is obtained as a 3D point in space corresponding to the inspector's line of sight. 3D gaze point $p_i$ is calculated by the gaze calculator in Fig.~\ref{fig:2}(a) from the image of the eye camera mounted in the HMD and the information from the ToF sensor. The coordinate system used in this study is shown in Fig.~\ref{fig:2}(b). The coordinate system of the 3D model of the bogie is defined as $\Sigma_{\mathrm{model}}$, and camera pose $c_i$ and 3D gaze point $p_i$, to be collected during the first periodic inspection shown in Fig.~\ref{fig:2}(a), are the pose and 3D point expressed on the 3D-model coordinate system $\Sigma_{\mathrm{model}}$ , respectively. The coordinate system of the robot used for the second and subsequent periodic inspections is defined as $\Sigma_{\mathrm{robot}}$ (shown in Fig.~\ref{fig:2}(b)). A 3D model of train bogie, necessary for planning the robot-camera trajectory to reach camera poses, is assumed to be known and can be derived from existing CAD data or created by a 3D scanner.

In visual inspection of train bogies, different types of inspection components require different approaches for image-capturing. We define static inspection as cases where a single image is sufficient to inspect a component, whereas dynamic inspection refers to cases where a single image is insufficient due to the size or complexity of the component, as shown in Fig.~\ref{fig:3}. For instance, small components such as nuts, bolts, or split pins are typically classified as static inspection because they can be fully captured in a single image. In contrast, larger components such as axles or brake parts require dynamic inspection, where multiple images are needed to cover the entire component due to its size or extended surface area. Therefore, in this study, we extract a representative single camera pose for static inspection and multiple camera poses for dynamic inspection.

\section{Proposed Method}

\subsection{System Overview}

\begin{figure}[!t]
\centering
\includegraphics[width=\linewidth]{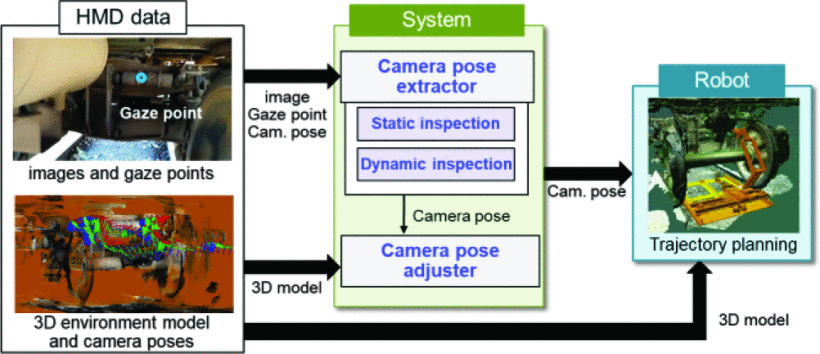}
\caption{System architecture. The system comprises camera pose extractor and camera pose adjuster. Camera pose extractor extracts camera poses to capture images for static and dynamic inspection components from HMD data. Camera pose adjuster adjusts the camera poses to capture images in an environment where robot performs image capturing.}
\label{fig:4}
\end{figure}

An overview of the proposed robotic image capturing system, which consists primarily of a ``camera pose extractor'' and ``camera pose adjuster'', is shown in Fig.~\ref{fig:4}. Camera pose extractor extracts camera poses to capture images for inspections by applying 3D clustering and gaze speed classification on 3D gaze data recorded by HMD (later described in detail in IV-B). Camera pose adjuster adjusts the extracted camera poses to successfully capture images in a different environment than the environment where HMD data recorded. This allows the system to automatically determine camera poses based on the inspection data collected in a pit, allowing it to capture images of both dynamic and static inspections in environments with different constraints, such as yards (later described in detail in IV-C).

\subsection{Camera pose extractor}

\begin{figure}[!t]
\centering
\includegraphics[width=\linewidth]{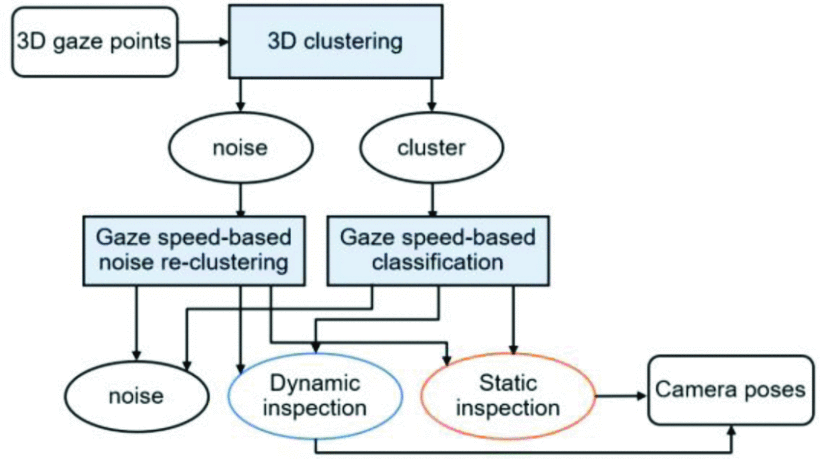}
\caption{Schematic of workflow of camera pose extractor.}
\label{fig:5}
\end{figure}

Camera pose extractor extracts the camera poses from the HMD data to capture images of target bogie components and outputs as waypoints of the inspection route of a robot. The procedure of extracting camera poses to capture images is described in Fig.~\ref{fig:5} and Algorithm 1. While the 3D clustering module ($\mathit{ClusterGaze}(\mathrm{P}_{\mathrm{valid}})$ function in Algorithm 1) is borrowed from our previous work \cite{ref12}, functions such as ClassifyCluster, ReclusterNoiseGaze, and FilterCameraPose, are newly developed in this work. The variables and functions used in Algorithm 1 are defined as follows:

$\mathrm{P}=\{\mathrm{p}_i;\ 1\leq i\leq N\}$ A set of 3D gaze points, where $\mathrm{p}_i$ is the $i$-th 3D gaze point and $N$ is the number of measurements.

$\mathrm{C}=\{\mathrm{c}_i;\ 1\leq i\leq N\}$ A set of camera poses, where $\mathrm{c}_i$ is the $i$-th camera pose represented by a $4\times4$ homogeneous transformation matrix.

$\mathrm{R}=\{(x_{\mathrm{tr}},y_{\mathrm{tr}},z_{\mathrm{tr}}),(x_{\mathrm{bl}},y_{\mathrm{bl}},z_{\mathrm{bl}})\}$ A set whose elements are the upper-right and lower-left vertices of a 3D rectangle.

$\mathrm{WP}=\{\mathrm{wp}_i;\ 1\leq i\leq N_e\}$ A set of extracted waypoints, where $\mathrm{wp}_i$ is the $i$-th waypoint represented by a $4\times4$ homogeneous transformation matrix, and $N_e$ is the total number of waypoints.

$S_{\mathrm{cluster}}=\{s_i;\ 1\leq i\leq N_c\}$ A set of clusters, where $s_i$ is the $i$-th cluster, and $N_c$ is the total number of clusters.

$S_{\mathrm{noise}}=\{n_i;\ 1\leq i\leq N_n\}$ A set of noise, where $n_i$ is the $i$-th noise 3D gaze point, and $N_n$ is the total number of noise gaze points.

$S_{\mathrm{dynamic}}=\{s_d;\ 1\leq i\leq N_d\}$ A set of \emph{dynamic inspection} clusters, where $s_d$ is the $i$-th cluster, and $N_d$ is the total number of clusters.

$S_{\mathrm{static}}=\{s_s;\ 1\leq i\leq N_s\}$ A set of \emph{static inspection} clusters, where $s_s$ is the $i$-th cluster, and $N_s$ is the total number of clusters.

\begin{figure}[!t]
\centering
\begin{minipage}{\columnwidth}
\hrule\smallskip
\textbf{Algorithm 1} Procedure for extracting robot-camera poses for capturing images for inspection
\smallskip\hrule\smallskip
\textbf{Require:} P, C, R\\
\textbf{Ensure:} WP
\medskip

\noindent$\mathrm{P}_{\mathrm{valid}}\Leftarrow\mathit{RemoveInvalidGaze}(\mathrm{P})$\\
$S_{\mathrm{cluster}},S_{\mathrm{s\_noise}}\Leftarrow\mathit{ClusterGaze}(\mathrm{P}_{\mathrm{valid}})$\\
$S_{\mathrm{d\_cluster}},S_{\mathrm{s\_cluster}}\Leftarrow\mathit{ReclusterNoiseGaze}(S_{\mathrm{noise}})$\\
$S_{\mathrm{d\_classify}},S_{\mathrm{s\_classify}}\Leftarrow\mathit{ClassifyCluster}(S_{\mathrm{cluster}})$\\
$S_{\mathrm{dynamic}}\Leftarrow S_{\mathrm{d\_cluster}}\cup S_{\mathrm{d\_classify}}$\\
$S_{\mathrm{static}}\Leftarrow S_{\mathrm{s\_cluster}}\cup S_{\mathrm{s\_classify}}$\\
$\mathrm{WP}_{\mathrm{cand}}=\phi$\\
\textbf{for each} $s$ \textbf{in} $\{S_{\mathrm{dynamic}},S_{\mathrm{static}}\}$ \textbf{do}\\
\hspace*{1em}$\mathrm{inds}\Leftarrow\mathit{ExtractRepresentativePointIndex}(s)$\\
\hspace*{1em}$\mathrm{wp}_i\cup\{\mathrm{c}_{\mathrm{inds}}\}$\\
\hspace*{1em}$\mathrm{WP}_{\mathrm{cand}}=\mathrm{WP}_{\mathrm{cand}}\cup\mathrm{wp}_i$\\
\textbf{end for}\\
$\mathrm{WP}_{\mathrm{cand}}\Leftarrow\mathit{FilterCameraPose}(\mathrm{WP}_{\mathrm{cand}})$\\
$\mathrm{WP}\Leftarrow\mathit{CheckWayPointInRegion}(\mathrm{WP}_{\mathrm{cand}},\mathrm{R})$\\
$\mathrm{WP}\Leftarrow\mathit{SortWayPointByIndex}(\mathrm{WP})$
\smallskip\hrule
\end{minipage}
\end{figure}

$\mathit{RemoveInvalidGaze}(\mathrm{P})$ is a function that filters out 3D gaze points $\mathrm{p}_i$ from set P when depth data is missing.

$\mathit{ClusterGaze}(\mathrm{P}_{\mathrm{valid}})$ is a function that clusters 3D gaze points $p_i$ around inspected components, calculates each cluster's representative point, and sets corresponding camera poses as waypoints. The number of clusters is expected to be unknown because the number of components subject to visual inspection depends on inspection details and each inspected train bogie. In addition, although 3D gaze points $p_i$ are densely clustered in the vicinity of an inspected component, the degree of sparseness may vary from component to component due to differences in the complexity of components and items to be inspected. Therefore, in this work, we use HDBSCAN \cite{ref19} as the clustering method, which works effectively even under the conditions that the number of clusters is unknown and the degree of sparseness differs for each cluster. Please refer to our previous method \cite{ref12} for further detailed explanation.

$\mathit{ClassifyCluster}(S_{\mathrm{cluster}})$ is a function that classifies the clusters into dynamic inspection and static inspection based on the average gaze speed of each cluster (``Gaze speed-based classification'' in Fig.~\ref{fig:5}). In our previous work, the clusters were implicitly treated as static inspections. However, some dynamic inspections were mistakenly classified as static inspections. For example, when the head-mounted device approaches a large target component during a dynamic inspection, the gaze points may temporarily concentrate, causing the system to wrongly classify the cluster into static inspection. Additionally, the gaze may move in one direction but temporarily return to a specific point of interest for closer inspection before resuming its original direction. By using the average gaze speed to classify clusters, these misclassifications can be significantly reduced. Note that gaze speed is normalized by the distance between the camera and the target components. Even with the same angular gaze speed, the actual movement speed of the gaze increases with distance from the object. As a result, gaze speed varies depending on the inspection distance, leading to potential misclassification of dynamic inspections. By normalizing gaze speed, we ensure more accurate classification, minimizing errors caused by variations in object distance. This normalization allows our method to be effective across different inspection settings, improving adaptability.

$\mathit{ReclusterNoiseGaze}(S_{\mathrm{noise}})$ is a function designed to improve the accuracy of inspection data clustering by reclassifying noise gaze points into static and dynamic inspection groups. The function achieves this by using the normalized gaze speed (``Gaze speed-based noise reclustering'' in Fig.~\ref{fig:5}). It groups gaze points that are temporally continuous and consistent in motion characteristics: those moving at a relatively constant low speed below a threshold are considered static inspections, while those that maintain a higher speed than the threshold are classified as dynamic inspections. This segmentation based on both temporal continuity and speed ensures that the clusters more accurately reflect the inspection behaviors observed during data collection. This procedure ensures that noise gaze data is re-evaluated and correctly re-clustered into static and dynamic inspection groups, improving the overall coverage of the inspection process by refining the selection of representative gaze points for camera pose extraction. Note that the clusters with fewer than three gaze points are excluded, based on the concept of "fixation", which refers to brief periods when the eyes remain fixed on a particular area in order to extract visual information. Many studies report that fixations durations of 100-150 ms \cite{ref17,ref18}, which corresponds to approximately 3-5 frames in 30 fps HMD data. Motivated by the need to identify all target components without omission to ensure thorough inspection, we prioritized recall over precision, leading us to select the lower bound of 3 frames as a minimum cluster size. This conservative approach ensures that even the shortest meaningful fixations are captured, minimizing the risk of overlooking potential inspection targets.

$\mathit{ExtractRepresentativePointIndex}(s)$ is a function that calculates the representative point from 3D gaze points $p_i$ belonging to each cluster and determines the index of the representative point. In this work, the 3D gaze point with the median coordinate value of the 3D gaze points is selected as the representative point of static inspection, while all the 3D gaze points are selected as the representative points of dynamic inspection. Because the representative point has a corresponding camera pose, the camera pose associated with the representative point index is extracted and used as a waypoint.

$\mathit{FilterCameraPose}(\mathrm{WP}_{\mathrm{cand}})$ is a function that efficiently reduces redundant waypoints by leveraging positional and orientational information. It computes forward-point positions for each candidate waypoint, representing the camera's viewing direction at a fixed distance (1.0 m in this work). For consecutive waypoint candidates (e.g., $\mathrm{WP}_1$, $\mathrm{WP}_2$, $\mathrm{WP}_3$), the function calculates the distance between their forward points. If the distance between $\mathrm{WP}_1$ and $\mathrm{WP}_2$ is below a threshold (0.15 m in this work), $\mathrm{WP}_2$ is excluded as redundant, and the comparison continues with $\mathrm{WP}_1$ and $\mathrm{WP}_3$. If the distance exceeds the threshold, $\mathrm{WP}_3$ is added to the retained poses. This process continues with $\mathrm{WP}_3$ and subsequent poses. This filtering ensures that the captured images from the filtered waypoints are sufficient for thorough and detailed inspection while decreasing redundancy, making it suitable for time-efficient remote inspection.

$\mathit{CheckWayPointInRegion}(\mathrm{WP}_{\mathrm{cand}},\mathrm{R})$ is a function that selects waypoints within the predefined inspection region R, excluding camera poses unrelated to the actual inspection, such as camera poses during preparatory and concluding activities (for example, preparation for the inspection and tidying up after the inspection). Region R is defined according to the 3D model and R is simplified as a 3D rectangle defined by its diagonal vertices.

$\mathit{SortWayPointByIndex}(\mathrm{WP})$ is a function that sorts waypoints in ascending order by the index of the camera pose that was used as the waypoint in a way that enables the robot to capture images in the same sequence as the inspector's manual inspection, simplifying the remote inspection process.

\subsection{Camera pose adjuster}

\begin{figure}[!t]
\centering
\includegraphics[width=\linewidth]{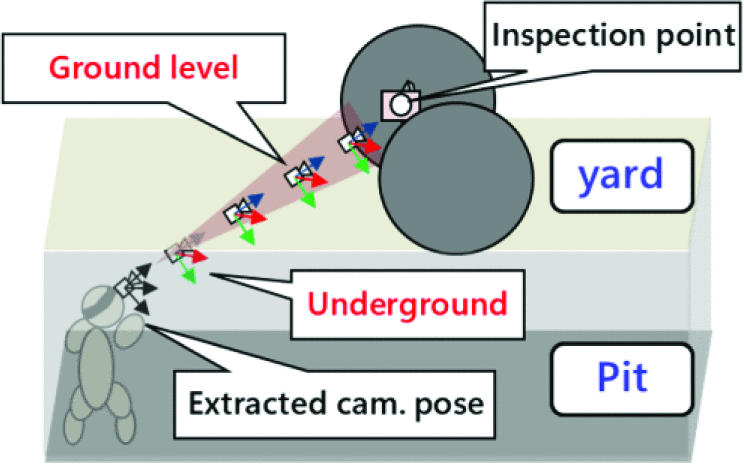}
\caption{Schematic of camera pose adjuster. Camera poses are translated along the optical axis so that the robot can maintain an effective viewpoint and capture appropriate inspection images despite the differences between the pit and yard environments.}
\label{fig:6}
\end{figure}

\begin{figure*}[!t]
\centering
\includegraphics[width=0.93\linewidth]{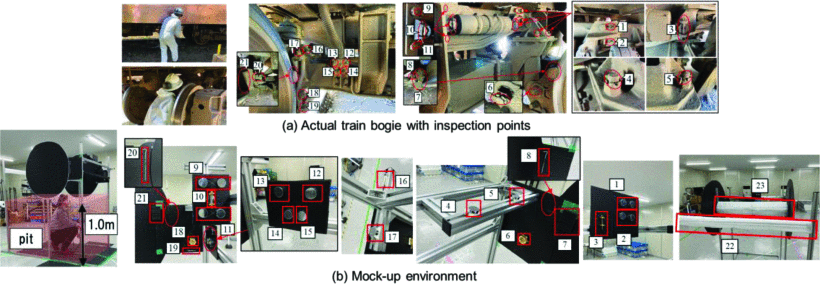}
\caption{Overview of our experiment environment compared with a real train bogie. The numbers of the bottom images indicate the ID of target components in this work. (a) Actual train used in operated by Hitachinaka Kaihin Railways, Japan. (b) Mock-up environment replicating the types and spatial relationships of actual components.}
\label{fig:7}
\end{figure*}

Camera poses recorded by the HMD in a pit environment may not be directly applicable in a yard due to differences in terrain and the presence of obstacles such as railway sleepers. For instance, a pose that is valid in an underground pit might be obstructed or even inaccessible in a yard setting. To address this, the camera pose adjuster modifies the initial waypoints (camera poses) to account for environmental differences.

Various methods have been proposed for determining optimal image capture poses within the context of next-best-view planning framework \cite{ref20,ref21}. However, these methods are typically computationally intensive and may involve changing the camera's orientation (i.e., its optical axis direction). Changing the orientation can cause occlusions or obscure the view of the target components, resulting in unsuitable images for inspection purposes.

In our approach, the adjustment is simplified by translating the camera pose along its optical axis without applying any rotational changes (Fig.~\ref{fig:6}). The translation distance is determined independently for each pose. This is necessary not only because the size and position of nearby objects vary but also due to the specific spatial constraints and obstacles present in the target inspection area. By applying this targeted translation, the camera pose adjuster ensures that the robot maintains an effective viewpoint to capture appropriate inspection images despite differences between the pit environment and the yard environment.

\section{Experimental Setup}

\subsection{Overview}

\begin{figure}[!t]
\centering
\includegraphics[width=0.78\linewidth]{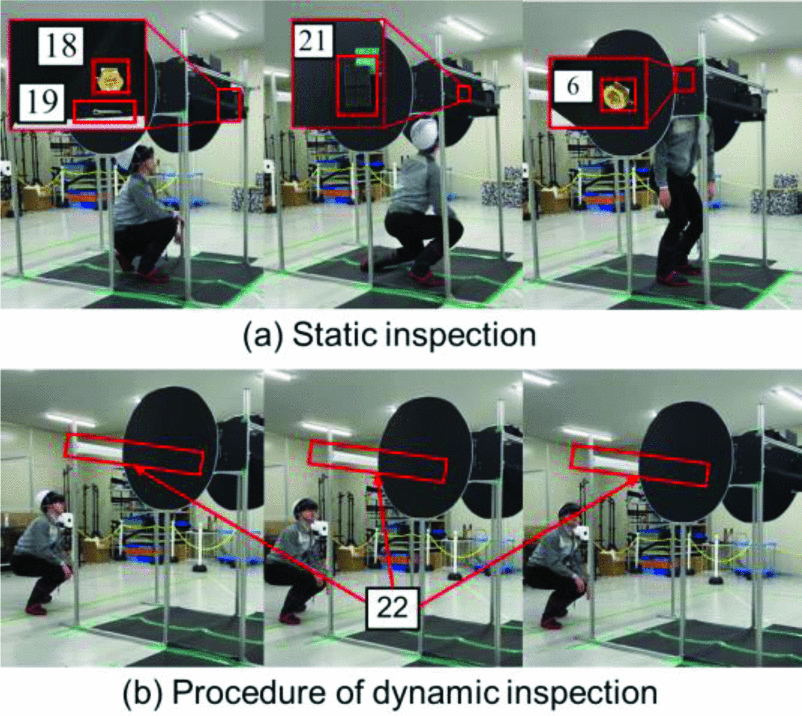}
\caption{Timelapse images of inspection procedures of (a) static and (b) dynamic inspections.}
\label{fig:8}
\end{figure}

To validate the proposed camera-pose extractor (Section IV-B) and adjuster (Section IV-C), we conducted image-capturing experiments for visual inspection. A mock-up environment (Fig.~\ref{fig:7}(b)) was created to replicate a real train bogie in a pit inspection setting (Fig.~\ref{fig:7}(a)), aligned with actual vehicle configurations of the train operated by Hitachinaka Kaihin Railways, for a fair and unbiased evaluation. The number of target components during the inspection procedure was 23. The numbered components in Fig.~\ref{fig:7} for visual inspection are roughly categorized as follows: nuts (Nos. 12 to 15), split pins (Nos. 3 to 6, 10 and 16 to 19), wires (Nos. 1, 2, 9, and 11), brake parts (Nos. 7, 8, 20, and 21), and axles (Nos. 22 and 23). Since dynamic inspection was out of scope in our previous work and not addressed, we added axles to validate our camera pose extractor (Section IV-B). The experiment proceeded as follows:

\begin{enumerate}
\item The HMD-wearing inspector conducted an inspection in the mock-up setting depicted to collect inspection data, as shown in Fig.~\ref{fig:8}. Since we were unable to prepare an actual pit workspace in our lab, we positioned the replicated inspection components 1.0 meter (approximately the same height as the actual pit) higher than their actual height to simulate the underground workspace.
\item Robot-camera poses were then experimentally extracted from all the HMD-captured inspection data with our method (Section IV). The extracted poses were then adjusted for image-capturing experiment conducted in a yard-replicating simulation environment.
\item We verified whether the robot can successfully reach the adjusted camera poses and capture target images of components in a simulation environment that replicates a yard. To emulate the yard setting, we removed the lower 1 m of the pit model, thereby eliminating the underground workspace.
\end{enumerate}

\subsection{HMD data collecting experiment}

An inspector, who was untrained and had never used an HMD, wore a Microsoft HoloLens 2 integrated helmet \cite{ref22} for data collection. To replicate the inspection performed by a skilled inspector, the inspector was allowed to learn from the inspection data of a skilled inspector from Hitachinaka Kaihin Railways and practice the inspection procedure multiple times beforehand. The HMD-wearing inspector recorded data via a modified StreamRecorder from the HoloLens2ForCV library \cite{ref23}, modified to start and stop recording and to display holograms. The implementation of HDBSCAN used the hdbscan clustering library \cite{ref24}, and the default HDBSCAN parameters were used in this experiment.

Before the HMD-recording experiment, the inspector was instructed to focus on each target inspection point for several seconds.

\subsection{Trajectory planning and Image-capturing simulation}

\begin{figure}[!t]
\centering
\includegraphics[width=\linewidth]{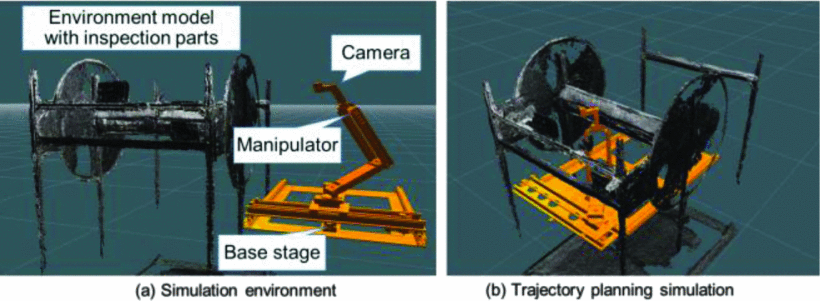}
\caption{Overview of the simulation environment with the 3D environment model and robot model used in our simulation. The robot model comprises camera, manipulator, and base stage. The manipulator has six active joints, with a camera mounted at the tip. The base stage is equipped with wheels (hidden) and the manipulator.}
\label{fig:9}
\end{figure}

For trajectory planning simulation, we employed the same hardware as our previous work \cite{ref12}, which was designed to navigate underneath the train bogie to autonomously photograph inspection points from below (Fig.~\ref{fig:9}). Since the robot needs freedom of movement to adapt the camera pose while avoiding collisions in the complex environment under the train, it has a camera, 6-DOF manipulator, and a base stage. The Intel RealSense D405 camera is mounted at the tip of the manipulator. The images captured by this camera were simulated by using rviz\_camera\_stream package \cite{ref25}, which publishes a rendered camera video stream. The base stage enables translational movement of the camera-mounted manipulator. Although the manipulator's six degrees of freedom allow for various camera poses, its reach is insufficient for the broad inspection area around the bogie. It is equipped with a base stage granting the manipulator two additional translational degrees of freedom that allow it to take up the HMD-captured camera poses while avoiding obstacles. The trajectory planner of the robot system utilizes MoveIt! \cite{ref26} in the Robot Operating System (ROS) \cite{ref27} with AnytimePathShortening \cite{ref28}, which selects the shorter of the paths generated by using PRM* \cite{ref29}, and RRT* \cite{ref30}.

\section{Results and Discussion}

For evaluation, we used our previous method \cite{ref12} as the baseline. Table~\ref{tab:extraction} shows the evaluation results of camera pose extraction in both cluster-based and pose-based metrics. As static inspections require a single camera pose while dynamic inspections require multiple poses, defining a uniform evaluation metric is challenging. Therefore, we conducted evaluations using two metrics: the number of extracted clusters (cluster-based metric) and the number of extracted camera poses (pose-based metric) (Table~\ref{tab:extraction}).

\begin{table*}[!b]
\caption{Evaluation of camera pose extraction}
\label{tab:extraction}
\centering
\renewcommand{\arraystretch}{1.2}
\begin{tabular}{|c|ccc|ccc|c|}\hline
\multirow{2}{*}{Method} & \multicolumn{3}{c|}{Cluster-based [\%]} & \multicolumn{3}{c|}{Pose-based [\%]} & \multirow{2}{*}{\shortstack{Extracted dynamic\\inspection components}}\\\cline{2-7}
 & Recall & Prec. & F & Recall & Prec. & F & \\\hline
Baseline \cite{ref12} & 91.3 & 51.2 & 65.6 & 91.3 & 51.2 & 65.6 & 0/2 \\\hline
Ours & 100.0 & 35.4 & 52.3 & 100.0 & 23.2 & 37.7 & 2/2 \\\hline
\end{tabular}
\end{table*}

In cluster-based metric, recall refers to the ratio of the number of inspection components visible in the representative color image(s) of extracted clusters (TP), to the number of all the target inspection components correctly extracted (equivalent to TP+FN, which is 23 here). Precision refers to the ratio of the TP to the number of clusters being extracted for inspection (TP+FP, or $N_d+N_s$ in IV-B). Our method achieved 100\% recall, outperforming the baseline, which achieved 91.3\%. This improvement stems from the baseline's failure to extract dynamic inspection components (ID 22, 23 in Fig.~\ref{fig:5}), whereas our method successfully identified them. Conversely, the baseline showed higher precision and F-score. In railway inspection, missing a defect can severely compromise safety. Thus, our method is designed to maximize recall, ensuring that all inspection targets are identified.

In pose-based metric, precision is the ratio TP (inspection components visible in images corresponding to the extracted poses) to TP+FP (total extracted camera poses, or $N_e$ in IV-B), respectively. Definition of pose-based recall is identical to that of cluster-based recall. The baseline recorded much higher score in precision and F-score. This is primarily caused by the extracted multiple camera poses for dynamic inspections, which increases the number of extracted poses (FP), even though they are necessary to cover large components comprehensively. In contrast, the baseline algorithm, which failed to detect dynamic inspection components (0/2), maintained higher precision and F-score by extracting fewer poses. This trade-off reflects the emphasis on minimizing the risk of missing inspection targets, because missed inspection targets would require human inspectors to perform additional manual inspections, increasing the overall inspection cost and workload.

\begin{figure}[!t]
\centering
\includegraphics[width=\linewidth]{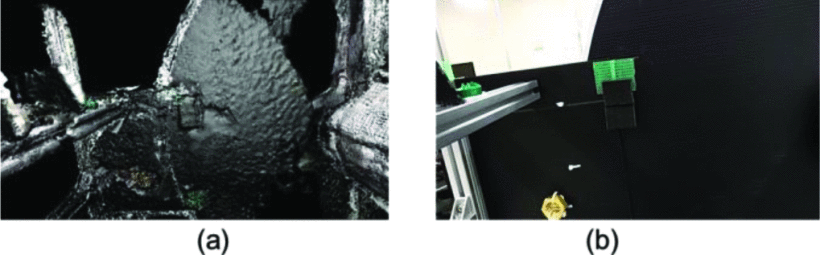}
\caption{Example of captured image of ID 6. (a) Rendered camera image in the simulation. (b) Image captured in the real world from a similar camera pose.}
\label{fig:10}
\end{figure}

\begin{table}[H]
\caption{Image-capturing results in a yard simulation}
\label{tab:yard}
\centering\footnotesize
\setlength{\tabcolsep}{3.3pt}
\renewcommand{\arraystretch}{1.2}
\begin{tabular}{|l|*{8}{c|}}\hline
ID & 1 & 2 & 3 & 4 & 5 & 6 & 7 & 8 \\\hline
Baseline \cite{ref12} & \yes & \yes & \yes & \yes & \no & \no & \no & \yes \\\hline
Ours & \yes & \yes & \yes & \yes & \yes & \yes & \yes & \yes \\\hline
ID & 9 & 10 & 11 & 12 & 13 & 14 & 15 & 16 \\\hline
Baseline \cite{ref12} & \yes & \yes & \yes & \no & \no & \no & \no & \yes \\\hline
Ours & \yes & \yes & \yes & \yes & \yes & \yes & \yes & \yes \\\hline
ID & 17 & 18 & 19 & 20 & 21 & 22 & 23 & \\\hline
Baseline \cite{ref12} & \yes & \yes & \yes & \yes & \no & \no & \no & \\\hline
Ours & \yes & \yes & \yes & \yes & \yes & \yes & \yes & \\\hline
\end{tabular}
\end{table}

The results of image-capturing experiment in a simulation environment replicating a yard setting are shown in Table~\ref{tab:yard} and Fig.~\ref{fig:10}. Table~\ref{tab:yard} shows whether the robot was able to capture images of the components shown in Fig.~\ref{fig:7}. Fig.~\ref{fig:10}(a) shows an example of a rendered image by the robot in the simulation, together with the captured in the real world from a similar camera pose (Fig.~\ref{fig:10}(b)).
Images of all 23 components were successfully captured by our approach, while the previous method could capture images of 13 components. This improvement is due to the camera pose extractor, which can handle dynamic inspection properly (ID 22 and 23), and the camera pose adjuster, which converted inaccessible poses---such as those requiring a low viewing angle (Fig.~\ref{fig:8}(a))---into feasible poses for the robot.

\section{Conclusion}

In this work, we proposed a method for extracting camera poses from HMD-captured data for remote inspection of train bogies. We developed an auto-photographing system to capture images of both small and large components even in environments different from the one where the HMD data was collected. Our method leverages the 3D position and speed of gaze points to extract inspection-relevant components and their corresponding camera poses, which are later adjusted to suit the operational environment without requiring additional HMD data collection. Experimental validation in both pit-based and yard-based environments demonstrated the system's ability to capture images of all 23 inspection components, including large components that previous methods missed.

\section*{Acknowledgment}

I would like to express my sincere gratitude to Hitachinaka Kaihin Railways for their cooperation and support in granting access to their maintenance site for data collection. Their willingness to accommodate our research team greatly contributed to the success of this study.

\IEEEtriggeratref{9}

\end{document}